\documentclass{article}
\PassOptionsToPackage{numbers,sort&compress}{natbib}
\usepackage[final]{nips_2017}
\usepackage[T1]{fontenc}
\usepackage[utf8]{inputenc}

\usepackage{amsmath,amssymb,amsfonts,amsthm,booktabs,graphicx,microtype}
\usepackage{xcolor,tikz}
\usetikzlibrary{arrows.meta}
\definecolor{refblue}{HTML}{174C91}
\usepackage[colorlinks=true,citecolor=refblue,linkcolor=refblue,urlcolor=refblue,
  pdftitle={Sleep Is All You Need},pdfauthor={Karcen Zheng},
  pdfsubject={Optimal scheduling under stochastic automation}]{hyperref}
\usepackage{url}
\AtBeginDocument{\providecommand{\doi}[1]{\href{https://doi.org/#1}{doi:\nolinkurl{#1}}}}
\makeatletter
\renewcommand{\@noticestring}{Preprint. Jan. 2027.}
\makeatother
\newcommand{\E}{\mathbb{E}}
\newcommand{\Prb}{\mathbb{P}}
\newcommand{\Bin}{\operatorname{Bin}}
\newcommand{\ind}{\mathbf{1}}
\newcommand{\Sleeper}{\textsc{Sleeper}}
\newtheorem{theorem}{Theorem}
\newtheorem{proposition}{Proposition}
\newcommand{\pagefig}[3]{\par\begin{minipage}{\linewidth}
  \centering #1\par
  \begingroup
  \captionoflocal{figure}{#2}\label{#3}\endgroup
  \end{minipage}\par}
\makeatletter
\newcommand{\captionoflocal}[2]{\def\@captype{#1}\caption{#2}}
\makeatother
\newenvironment{pagetable}[2]{\par\begin{minipage}{\linewidth}\centering
 \setlength{\abovecaptionskip}{0pt}\setlength{\belowcaptionskip}{7pt}
 \captionoflocal{table}{#1}\label{#2}\small}{\end{minipage}\par}
\title{Sleep Is All You Need}
\author{
  Jiacheng Zheng\thanks{Correspondence received during
  inference is processed at the next waking opportunity.}\\
  Ma Yinchu School of Economics, Tianjin University\\
  \href{mailto:karcenzheng@gmail.com}
  {\textcolor{blue}{\texttt{karcenzheng@gmail.com}}}
}
\begin{document}
\maketitle

\begin{abstract}
A programmer can spend the night repairing a defect that the next model release will fix by morning. We study a finite queue of such defects, a deadline, and a programmer who can resolve one issue per slot. We introduce \Sleeper{}, a scheduling policy that wakes the programmer when the expected cost of leaving one more issue open exceeds the cost of a patch. The last update precedes scoring. Each unresolved issue incurs a unit penalty. One threshold per slot implements the optimal policy. We prove that sleeping through the entire project is optimal exactly when the probability that an issue survives one release is at most the relative cost of fixing it. At a fixed mean rate of progress, releases that resolve issues together can make waking earlier optimal. On a synthetic benchmark with twelve issues and independent fixes, \Sleeper{} uses 2.43 human patches, clears the queue in 96.36\% of projects, and reduces expected loss by 11.97\% relative to the best fixed alarm. Training requires no waking examples.
\end{abstract}

\section{Introduction}

At 2 a.m.\ a researcher has two failing tests and enough time to fix both before a demonstration. A model update is due after each of the next two work sessions. Each update has a 30\% chance of fixing any given failure. Should the researcher start now?

Consider the tests themselves. One checks the parsing of dates and the other checks arithmetic. The next release may fix either independently. Now suppose both tests call the same faulty date parser through separate clients. A local workaround must be installed in each client. A single upstream change fixes both. If left alone, both projects have the same expected number of failures tomorrow morning. The researcher has only one pair of hands.

The Transformer made it possible to compute attention at many positions in parallel \citep{vaswani}. We study the remaining serial component of the system, the person attending to it. We adopt the convention of Big Sleep Theory \citep{big} and call a period with no human intervention \emph{sleep}. The machine continues to run, the deadline advances, and the researcher incurs no labor cost. Sleep has no direct reward in our objective. It must earn its place in the schedule.

We formulate the decision as a finite-horizon control problem in which a release can retire several open issues at once. We derive a threshold for waking, characterize how the joint distribution of fixes changes the value of waiting, and compare the resulting schedule with every fixed alarm time. The two tests above give the smallest instance in which knowledge of the release mechanism changes the first decision. At a patch cost of 0.45 times the loss from a missed test, the researcher with two unrelated failures should go to bed. The researcher with one faulty parser should put the kettle on.

\newpage
\pagefig{
\definecolor{edge}{HTML}{24323B}
\definecolor{lilac}{HTML}{E4DEF4}
\definecolor{ice}{HTML}{D8EAF5}
\definecolor{mint}{HTML}{D9F1E3}
\definecolor{peach}{HTML}{FDE2C9}
\definecolor{rose}{HTML}{F6D8DA}
\begin{tikzpicture}[
  x=1cm,y=1cm,font=\small,draw=edge,text=edge,
  link/.style={-{Stealth[length=1.8mm,width=1.35mm]},line width=.58pt,rounded corners=3pt},
  layer/.style={rounded corners=3pt,draw=edge,line width=.55pt,align=center,
           inner xsep=4pt,inner ysep=3pt,minimum height=.67cm,minimum width=3.52cm},
  side/.style={font=\footnotesize,align=center,inner sep=1pt},
  frame/.style={draw=black!55,line width=.55pt,rounded corners=7pt,fill=black!2}
]
\path[frame] (-2.13,.91) rectangle (2.13,4.72);
\path[frame] (4.15,.91) rectangle (8.41,4.72);
\node[font=\bfseries] at (0,6.12) {Planning};
\node[font=\bfseries] at (6.28,6.12) {Execution};
\node[align=center] (input) at (0,.24) {Terminal loss $V_0(n)=n$};
\node[layer,fill=ice] (trans) at (0,1.55) {Average over releases\\$F_k=K V_{k-1}$};
\node[layer,fill=peach] (diff) at (0,2.83) {Marginal value\\$D_k(n)=\Delta F_k(n)$};
\node[layer,fill=mint] (bell) at (0,4.1) {Bellman update\\$V_k(n)=F_k(n)-[D_k(n)-c]_+$};
\node[layer,fill=lilac] (out) at (0,5.35) {Wake thresholds $h_1,\ldots,h_T$};
\node[align=center] (read) at (6.28,.24) {Open issues $n$, time left $k$};
\node[layer,fill=lilac] (time) at (6.28,1.55) {Circadian encoding\\Read $h_k$};
\node[layer,fill=peach] (gate) at (6.28,2.83) {Self-hibernation\\$a=\mathbf{1}\{n\geq h_k\}$};
\node[layer,fill=rose] (work) at (6.28,4.1) {Human layer\\Remove $a$ issues};
\node[layer,fill=ice] (next) at (6.28,5.35) {Release and recount};
\draw[link] (input) -- (trans);
\draw[link] (trans) -- (diff);
\draw[link] (diff) -- (bell);
\draw[link] (bell) -- (out);
\draw[link] (bell.west) -- (-2.45,4.1) |- (trans.west);
\node[side,anchor=east] at (-2.54,2.85) {$T\times$};
\draw[link] (read) -- (time);
\draw[link] (time) -- (gate);
\draw[link] (gate) -- (work);
\draw[link] (work) -- (next);
\draw[link] (out.east) -- (3.14,5.35) |- (time.west);
\draw[link] (next.east) -- (8.77,5.35) |- (read.east);
\node[side,anchor=west] at (8.84,2.86) {$T\times$};
\end{tikzpicture}
}{The \Sleeper{} architecture. The planner starts at the deadline and works backward. The programmer starts with the original queue and works only when its size reaches the stored threshold. Both passes take $T$ steps. Only one of them requires a programmer.}{fig:architecture}

\section{Background}

\paragraph{Waiting for better hardware and software.}
Gottbrath et al.\ \citep{slack} asked when waiting to buy a faster computer would bring a long calculation to an earlier finish. Liu and Zheng \citep{big} studied a related decision for AI projects. They distinguish work that carries over to the next model from work tied to the current one, and derive a project size at which to start. We study individually replaceable patches. After each update the programmer can resume work, suspend it again, or discover that the project has shipped.

\paragraph{What a release fixes.}
Kwa et al.\ \citep{kwa} measure capability by the human time required for tasks a model completes with 50\% probability. Our unit of observation is a previously failing test that now passes. An estimate of the first quantity supplies no joint distribution for the second. The distinction matters even for a queue of size two. Tests must also discriminate correct output from plausible output. Liu et al.\ \citep{evalplus} showed that augmenting test suites exposed errors missed by the original evaluation. For this reason the queue in Figure~\ref{fig:architecture} removes only verified fixes.

\paragraph{The price of a human patch.}
In an experiment with 453 professionals, access to ChatGPT reduced average writing time by 40\% \citep{noy}. In a study of 16 experienced developers working on 246 tasks in familiar repositories, access to early-2025 AI tools increased completion time by 19\% \citep{becker}. Those studies measure work in different settings. We specify the cost of a patch directly and vary it across experiments. This keeps the choice to work today distinct from the speed of a person already at work.

\section{Model architecture}

\subsection{The residual queue}

The project starts with $N\geq 1$ open issues and $T\geq 1$ slots. We index slots by the number $k$ remaining, including the current one. Let $N_k$ denote the open count at the start of slot $k$, with $N_T=N$. Each issue has a fixed acceptance test, requires one slot of human work, and carries unit loss if open at the deadline. Issues are exchangeable. Once a test passes, it stays green.

A human patch is local. It can repair one client of a shared library. A model upgrade can change the library itself. The accounting unit is the failing client, so a single upstream change may retire many units of work. A programmer who can edit the library directly would have a different action set.

\newpage
\subsection{The release layer}

The programmer observes $N_k=n$ and chooses $A_k\in\{0,1\}$ with $A_k\le n$. A human patch costs $0<c<1$ and immediately closes one issue. An independent draw $U_k\in[0,1]$ then specifies the fraction of unresolved issues expected to survive the release. Conditional on $U_k$, these issues survive independently. The final release precedes scoring. For a common distribution of $U_k$ with mean $s$,
\begin{equation}
 N_{k-1}\mid (N_k=n,A_k=a,U_k=u)\ \sim\ \Bin(n-a,u),
 \qquad \E U_k=s .
 \label{eq:transition}
\end{equation}
A small $s$ describes rapid automation. An issue left alone for $k$ slots survives with probability $s^k$. Two issues surviving the same release have correlated indicators whenever $U_k$ varies. Releases across slots are independent of one another and of past actions.

We charge for completed human patches and unresolved issues. A policy $\pi$ can use the history up to the current decision. Its expected loss is
\begin{equation}
 J_\pi(N,T)=\E_\pi\!\left[c\sum_{k=1}^T A_k+N_0\right].
 \label{eq:objective}
\end{equation}
There is no reward for early delivery, no new work arrives, and future releases can replace a patch without help from its author. These conditions describe a queue of temporary workarounds with a common due date. A test specification reused across models belongs outside this queue.

\subsection{Self-hibernation}

Let $V_k(n)$ be the minimum future loss at state $(k,n)$. Write $K_{mj}=\Prb\{\Bin(m,U)=j\}$ for the transition probabilities averaged over a fresh release. Define $F_k(m)$ as the expected continuation loss for $m$ issues just before that release. Backward induction \citep{bellman} gives
\begin{align}
 V_0(n)&=n,\qquad F_k(m)=\sum_{j=0}^{m}K_{mj}V_{k-1}(j), \label{eq:F}\\
 V_k(n)&=\min\{F_k(n),\ c+F_k(n-1)\},\quad n\geq1,\qquad V_k(0)=0. \label{eq:bell}
\end{align}
The first branch keeps the programmer asleep. The second buys one patch. Define $D_k(n)=F_k(n)-F_k(n-1)$ for $n\geq1$ and set $D_k(0)=0$. The self-hibernation rule is
\begin{equation}
 A_k=\ind\{D_k(N_k)>c\},\qquad V_k(n)=F_k(n)-[D_k(n)-c]_+ .
 \label{eq:gate}
\end{equation}
Here $[x]_+=\max(x,0)$. An exact tie is resolved in favor of sleep. In the last slot the comparison simplifies to $D_1(n)=s$ for every $n>0$. The last patch competes directly with the last update.

\subsection{Circadian encoding and multi-phase sleep}

The clock stores $k$, the distance to the deadline. Absolute time has no predictive content under independent, identically distributed releases. For every $k$ the difference $D_k(n)$ increases weakly with the backlog, as proved in Section~\ref{sec:why}. The alarm therefore stores one integer
\begin{equation}
 h_k=\min\{n\in\{1,\ldots,N\}:D_k(n)>c\},\qquad \min\varnothing=N+1.
 \label{eq:threshold}
\end{equation}
On each pass the programmer works if $N_k\ge h_k$. A large update can reduce $N_{k-1}$ below the next threshold and send the programmer back to sleep. The same policy handles an empty queue, for which repeated calls to the human layer return zero.

\paragraph{A trace.}
Suppose the next four thresholds are $4,3,2,1$ and four issues remain. The programmer closes one. The release closes a second. With three slots left there are only two open issues, so the next alarm is suppressed. If the next release fixes nothing, the programmer resumes with two slots left. The action sequence begins with work, sleep, work. No change in the forecast was required.

\newpage
\section{Why sleep?}\label{sec:why}

\subsection{The useful lifetime of a patch}

Equation~\eqref{eq:transition} gives $\E N_{k-1}=s(\E N_k-\E A_k)$. Repeated substitution into the objective gives the following accounting identity for \emph{every} policy, including policies that change their mind after an update,
\begin{equation}
 \boxed{\displaystyle J_\pi(N,T)=Ns^T+\sum_{k=1}^{T}(c-s^k)\E_\pi A_k .}
 \label{eq:identity}
\end{equation}
The first term is the expected loss of an unattended project. A patch executed with $k$ releases to go costs $c$ and removes $s^k$ expected units of terminal loss. Under the same future releases, the issue would otherwise have closed automatically with probability $1-s^k$. We call that patch \emph{redundant at the deadline}. Its author can have been entirely correct at the time of the commit.

\begin{theorem}[Sleep Is All You Need]\label{thm:sleep}
For any nonempty initial queue and positive horizon, sleeping in every slot minimizes expected loss if and only if $s\leq c$. If $s<c$, every optimal policy uses zero human patches almost surely.
\end{theorem}

\begin{proof}
For $s\leq c$, each coefficient in \eqref{eq:identity} is nonnegative. Strict positivity forces $\E A_k=0$ for every $k$ at an optimum. For $s>c$, sleep until the final slot and patch one issue if any remain. A specified initial issue reaches that slot with probability $s^{T-1}>0$. The expected improvement is $(s-c)\Prb(N_1>0)>0$.
\end{proof}

If an issue survives one slot with probability $s=e^{-\lambda}$, the critical automation rate is $\lambda^\star=\log(1/c)$. Above it, human effort falls to zero and the sleep allocation attains its capacity $T$. The theorem uses the order of events in Section~3.2. A release delivered one minute after grading has a different value, which we compute in Section~\ref{sec:deprivation}.

\subsection{Which alarm should ring?}

\begin{proposition}[Wake thresholds]\label{prop:threshold}
For each $k$, $D_k(n)$ is nondecreasing in $n$ and bounded above by $s^k$. For each $n$, $D_k(n)$ is nonincreasing in $k$. Under the tie convention, the programmer sleeps whenever $n<k$ or $s^k\leq c$.
\end{proposition}

To see the first claim, take the discrete slopes of $V_{k-1}$ and add one issue before the release. Conditional on $U$, it survives with probability $U$. Its value upon survival is the slope at the new backlog. Averaging gives
\begin{equation}
 D_k(n)=\E\!\left[U\,\Delta V_{k-1}(1+B)\right],\qquad
 B\mid U\sim\Bin(n-1,U),
 \label{eq:slope}
\end{equation}
where $\Delta f(j)=f(j)-f(j-1)$. The minimum in \eqref{eq:bell} inserts the price $c$ into the sorted list of slopes of $F_k$. This preserves their order. Appendix~\ref{app:proof} derives the remaining claims.

An issue that survives until the deadline is valuable to patch. An issue that can safely occupy a later slot is also cheap to postpone. These two observations explain why $s^k>c$ alone cannot tell the programmer to get up. A calendar tells us how much a patch can save. The queue tells us whether the slot is scarce.

\begin{minipage}{\linewidth}
\hrule height .75pt
\vspace{4pt}
\textbf{Algorithm 1}\quad \Sleeper{} with a finite alarm clock\par
\vspace{3pt}\hrule\vspace{4pt}
\begin{tabular}{@{}r@{\quad}l@{}}
1 & \textbf{Input} $N,T,c$ and transition matrix $K$. Set $v=(0,1,\ldots,N)^\top$.\\
2 & \textbf{for} $k=1,\ldots,T$ \textbf{do}\\
3 & \quad $f\gets Kv$ and $d_n\gets f_n-f_{n-1}$ for $1\leq n\leq N$\\
4 & \quad $h_k\gets\min(\{n:d_n>c\}\cup\{N+1\})$\\
5 & \quad $v_0\gets 0$ and $v_n\gets f_n-[d_n-c]_+$ for $1\leq n\leq N$\\
6 & \textbf{for} $k=T,\ldots,1$ \textbf{do}\\
7 & \quad Read $N_k$. If $N_k\geq h_k$, dispatch one patch. Otherwise sleep.\\
8 & \quad Apply the release, run the acceptance tests, and record $N_{k-1}$.\\
\end{tabular}\par
\vspace{3pt}\hrule height .75pt
\end{minipage}

\newpage
\subsection{When the same update fixes everything}

For a fixed $s$, consider a one-parameter family of release mechanisms. With probability $1-\rho$ the release acts independently on each issue. With probability $\rho$ it either clears the entire queue or leaves it unchanged. Formally,
\begin{equation}
 U=\begin{cases}
 s &\text{with probability }1-\rho,\\
 1 &\text{with probability }\rho s,\\
 0 &\text{with probability }\rho(1-s).
 \end{cases}
 \label{eq:mixture}
\end{equation}
For $0<s<1$, two distinct issues have survival covariance $\operatorname{Var}(U)=\rho s(1-s)$ and correlation $\rho$. Every choice of $\rho$ gives the same expected unattended backlog $Ns^T$.

\begin{theorem}[The cost of common releases]\label{thm:order}
Let $U$ and $\widetilde U$ have the same mean. If $\E\phi(U)\leq\E\phi(\widetilde U)$ for every convex function $\phi$ on $[0,1]$, then $V_k^U(n)\leq V_k^{\widetilde U}(n)$ at every state. In \eqref{eq:mixture}, the optimal expected loss increases weakly with $\rho$.
\end{theorem}

The hypothesis is the convex order \citep{orders}. A large surviving queue makes human capacity scarce. The corresponding gain from a nearly empty queue stops once the programmer has enough slots to finish. Appendix~\ref{app:order} proves the result by applying convexity to the release operator before taking the minimum over actions.

\paragraph{Two tests at 2 a.m.}
For $N=T=2$ and $s>c$, the last-slot values at backlogs $0,1,2$ are $0,c,c+s$. Working immediately costs $c(1+s)$ in expectation. Sleeping for one slot costs $2cs+(s-c)\E U^2$ including optimal continuation. Thus
\begin{equation}
 D_2(2)=sc+(s-c)\big[s^2+\rho s(1-s)\big].
 \label{eq:two}
\end{equation}
At $s=0.70$ and $c=0.45$, this marginal value runs from $0.4375$ to $0.4900$. The alarm rings precisely when $\rho>5/21$. Independent failures cost $0.7525$ under the optimal policy. A common failure costs $0.7650$. The first decision changes even though a forecast for either individual test would be exactly right in both environments.

\pagefig{\includegraphics[width=\linewidth]{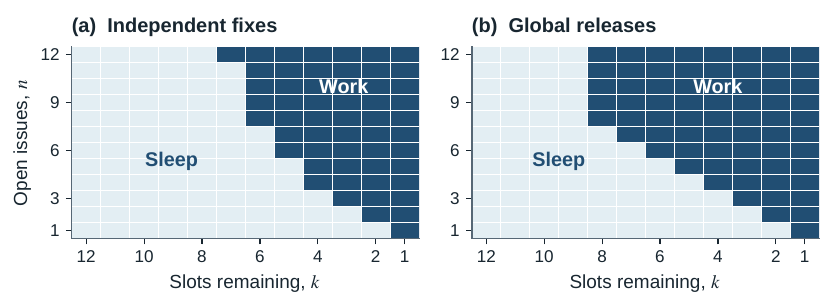}}{Optimal actions for $N=T=12$, $s=0.85$, and $c=0.25$. Time runs from left to right. The dark cells mark human work. With eight slots left and eight issues open, a global release process wakes the programmer. Independent fixes allow another slot of sleep.}{fig:regions}

\paragraph{The global case.}
For $\rho=1$, define $b=\min\{N,T,\#\{1\leq k\leq T:s^k>c\}\}$. Set one alarm with $b$ slots remaining and work until the queue clears or time runs out. The exact optimum is
\begin{equation}
 V_T(N)=(N-b)s^T+c\sum_{k=1}^{b}s^{T-k}.
 \label{eq:global}
\end{equation}
A single fixed alarm suffices because every update that leaves any work also leaves the entire unpatched queue. Appendix~\ref{app:global} gives the derivation.

\newpage
\section{Training}

\subsection{Data and batching}

All projects are synthetic. We begin with twelve failing tests, twelve available slots, and a charge of $0.25$ per human patch. One unresolved issue costs as much as four patches. Each release fixes any particular unpatched issue with probability $0.15$. We use $\rho\in\{0,0.5,1\}$ for independent, mixed, and global releases, respectively. A slot is one opportunity to act before an upgrade. Its duration in wall-clock time is unspecified.

For a backlog of $m$ issues before a release, the transition matrix is
\begin{equation}
 K_{mj}=(1-\rho)\binom{m}{j}s^j(1-s)^{m-j}
 +\rho\left[(1-s)\ind\{j=0\}+s\ind\{j=m\}\right].
 \label{eq:kernel}
\end{equation}
We evaluate all $N+1$ possible queue sizes in the same pass. The planner knows the release law. We vary the law directly to isolate the effect of dependence between fixes. Each row of $K$ sums to one, including the empty row $m=0$ where both indicators fire.

\subsection{Optimization and hardware}

Algorithm~1 requires $O(TN^2)$ arithmetic operations with a dense kernel. A rolling value vector requires $O(N)$ working storage in addition to the kernel and $T$ thresholds. The reference implementation retains the entire table for inspection. Each dispatch requires one comparison. No gradient step is taken, and the learning rate is left at zero. We used a CPU for both passes and reserved no GPU time.

\begin{pagetable}{Stored alarm thresholds in the twelve-issue benchmark. An entry of 13 suppresses the alarm at every feasible queue size. The column headed $12$--$9$ applies to each of the first four slots.}{tab:cuts}
\renewcommand{\arraystretch}{1.12}
\begin{tabular*}{.98\linewidth}{@{\extracolsep{\fill}}lrrrrrrrrr@{}}
\toprule
Slots remaining $k$ & $12$--$9$ & 8 & 7 & 6 & 5 & 4 & 3 & 2 & 1\\
\midrule
Independent &13&13&12&8&6&4&3&2&1\\
Mixed       &13&13& 9&7&5&4&3&2&1\\
Global      &13& 8& 7&6&5&4&3&2&1\\
\bottomrule
\end{tabular*}
\end{pagetable}

Table~\ref{tab:cuts} illustrates how release dependence enters the clock. With five slots left and five outstanding issues, the independent planner would wait for another update. The mixed planner would work. With four slots left the planners agree for every possible queue. A single threshold lookup can therefore isolate the entire effect of the forecast at a given state.

\subsection{Baselines and evaluation}

A fixed alarm reserves the last $b$ slots for uninterrupted work while the queue is nonempty. We enumerate $b=0,\ldots,T$ using each environment's true transition probabilities. The best fixed alarm receives the same forecast as \Sleeper{}. The endpoints give \emph{All sleep} and \emph{Always awake}. \emph{Last call} sets $b=1$. An additional policy calculates its thresholds under independence and uses them unchanged in the other two environments.

We propagate the distribution of $N_k$ forward through each policy, beginning with unit mass at $N$. We record expected patches $H$, expected unfinished issues $M$, the probability of a clean build $P_0=\Prb(N_0=0)$, and loss $J=cH+M$. The count of sleep slots is $T-H$, including slots after the queue clears. We report redundant patches as $R=\sum_k(1-s^k)\E A_k$.

A second implementation draws individual survival events for 200,000 projects per environment. It uses common random numbers across policies to estimate paired differences. We keep all simulated outcomes, including projects in which a release resolves every issue before the first alarm. Appendix~\ref{app:simulation} specifies the coupling and the numerical checks.

\newpage
\section{Results}

\subsection{Scheduling performance}

\begin{pagetable}{Exact results for twelve issues. We report patches $H$, redundant patches $R$, misses $M$, clean builds $P_0$, and loss $J$. Bold marks the minimum loss for each release law.}{tab:main}
\renewcommand{\arraystretch}{1.08}
\begin{tabular*}{\linewidth}{@{\extracolsep{\fill}}llrrrrr@{}}
\toprule
Release & Policy & $H$ & $R$ & $M$ & $P_0$ (\%) & $J$\\
\midrule
Independent & Always awake &6.885&5.178&0.000&100.00&1.7212\\
& All sleep &0.000&0.000&1.707&15.86&1.7069\\
& Last call &0.889&0.133&0.951&42.81&1.1735\\
& Best alarm ($b=4$)&2.604&0.980&0.082&93.34&0.7333\\
& \Sleeper{} &2.428&0.760&0.039&96.36&\textbf{0.6456}\\
\midrule
Mixed & Always awake &6.386&4.679&0.000&100.00&1.5966\\
& All sleep &0.000&0.000&1.707&61.27&1.7069\\
& Last call &0.421&0.063&1.349&63.04&1.4545\\
& Best alarm ($b=6$)&2.744&1.263&0.225&87.56&0.9115\\
& \Sleeper{} &2.740&1.207&0.174&88.36&\textbf{0.8588}\\
\midrule
Global & Always awake &5.718&4.011&0.000&100.00&1.4296\\
& All sleep &0.000&0.000&1.707&85.78&1.7069\\
& Last call &0.167&0.025&1.565&85.78&1.6065\\
& Best alarm ($b=8$)&2.532&1.394&0.569&85.78&\textbf{1.2019}\\
& \Sleeper{} &2.532&1.394&0.569&85.78&\textbf{1.2019}\\
\bottomrule
\end{tabular*}
\end{pagetable}

With independent fixes, reading the queue reduces loss by 11.97\% relative to the best alarm. It saves 0.176 patches and raises the clean-build rate by 3.02 percentage points. In 20.74\% of simulated projects the programmer works in at least two separate bouts.

Relative to \emph{Always awake}, \Sleeper{} saves 64.73\% of human patches at a cost of 3.64 percentage points in clean builds. Subsequent releases would have supplied 5.178 of the 6.885 patches written by the always-awake programmer. Most of the work was correct twice.

\pagefig{\includegraphics[width=\linewidth]{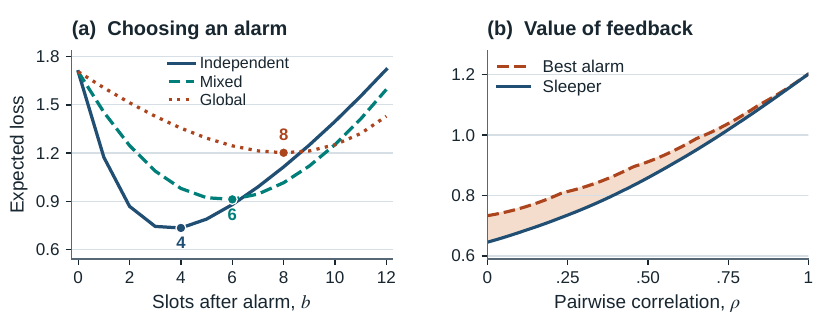}}{The best alarm reserves four, six, or eight slots. Shading in panel (b) marks the reduction in expected loss from observing the queue. The curves meet at $\rho=1$.}{fig:cost}

\paragraph{Common releases.}
Holding $s$ fixed, global releases raise minimum loss by 86.18\% over independent fixes. With global releases, \emph{All sleep} and \Sleeper{} both clear 85.78\% of projects. On the remaining projects they leave twelve and four issues open, respectively. A leaderboard that counts only clean builds gives them the same score.

\newpage
\subsection{Sleep deprivation}\label{sec:deprivation}

We force a patch in each of the first $d$ slots whenever work remains, then return control to \Sleeper{}. In a separate experiment the last release arrives after the deadline. We replace $K$ by the identity in slot one and evaluate the original and reoptimized policies. Table~\ref{tab:deprive} uses independent releases.

\begin{pagetable}{Forced early work and a late update. The first block changes only the permitted actions. The second changes the time of the last release. All costs use $c=0.25$.}{tab:deprive}
\renewcommand{\arraystretch}{1.1}
\begin{tabular*}{.98\linewidth}{@{\extracolsep{\fill}}lrrrrr@{}}
\toprule
Intervention & $H$ & $R$ & $M$ & $P_0$ (\%) & $J$\\
\midrule
Unrestricted &2.428&0.760&0.039&96.36&0.6456\\
Force first slot &3.195&1.516&0.028&97.33&0.8266\\
Force first two &3.928&2.239&0.018&98.26&0.9998\\
Force first four &5.277&3.574&0.004&99.61&1.3231\\
Force first six &6.393&4.686&0.0002&99.98&1.5984\\
\midrule
Late release, original policy &2.428&0.465&0.045&95.76&0.6523\\
Late release, reoptimized &2.502&0.520&0.026&97.65&0.6518\\
\bottomrule
\end{tabular*}
\end{pagetable}

One compulsory early patch raises expected loss by 28.05\%. It adds 0.767 patches in total and 0.756 redundant patches. The clean-build rate rises by less than one percentage point. At four compulsory slots the loss has more than doubled. The programmer who turns up early has an excellent chance of solving a problem that will solve itself.

With the last update postponed, an unpatched issue survives the last slot with certainty. The final marginal value becomes one. For $c<1$ the programmer patches whenever any issue remains in that slot. At the benchmark parameters, reoptimization brings the work forward and increases the clean-build rate from 95.76\% to 97.65\%. An alarm set for the model's release date and one set for the submission deadline have different jobs.

\subsection{Generalization across schedules}

We evaluate a grid of 5,500 synthetic environments spanning five queue sizes, four horizons, eleven survival rates, five costs, and five correlations. We use an absolute loss tolerance of $10^{-9}$ for comparisons. The adaptive rule strictly improves on the best fixed alarm in 1,530 cases. The largest reduction is 0.1428 loss units at $(N,T,s,c,\rho)=(12,16,0.95,0.40,0)$. The fixed rule attains the optimum in every global environment, as predicted by \eqref{eq:global}.

We also freeze a policy designed for independent fixes and deploy it under mixed releases. Its loss is 0.8755, compared with 0.8588 after accounting for dependence. Its clean-build rate falls from the correctly specified policy's 88.36\% to 82.92\%. The marginal success forecast is accurate for every test. The scheduling error comes entirely from ignoring which tests tend to fail together.

\paragraph{Who gets woken up unnecessarily?}
For each queue size reached under the best fixed alarm, we price the action it takes against the optimal action at that state. The calculation in Appendix~\ref{app:attribution} attributes 87.34\% of the independent-release loss gap to waking when it would pay to wait. The other 12.66\% comes from sleeping through a backlog that calls for help. The largest single error occurs on the first morning the alarm rings.

\section{Conclusion}

Each upgrade offers a chance to retire work before anyone performs it. With replaceable patches and a fixed deadline, we can price that chance using the number of releases left. We can price the remaining human capacity using the queue. A single threshold per slot combines the two prices. When $s\leq c$, the entire alarm table can be discarded.

The two researchers at 2 a.m.\ can now make their decisions. One goes to sleep. The other repairs a client of the shared parser. Both set the same test suite to run in the morning. Neither sets an alarm to watch it run.

\newpage
\bibliographystyle{unsrtnat}
\bibliography{references}

\clearpage
\appendix
\section{Structure of the optimal policy}\label{app:proof}

\subsection{Discrete convexity}

A function on $\{0,\ldots,N\}$ is discretely convex when its successive slopes are nondecreasing. Write $v_j=\Delta V_{k-1}(j)$ and $d_j=\Delta F_k(j)$ for $j\geq1$. The terminal values have slopes equal to one. Suppose $0\leq v_1\leq\cdots\leq v_N\leq s^{k-1}$, with $s^0=1$.

Couple the releases from queues of size $j-1$ and $j$ by drawing one $U$ and using the same survival trials for the first $j-1$ items. The additional item changes the continuation value only when it survives. With $B_{j-1}$ equal to the number of surviving original items, the conditional expected change is $U v_{1+B_{j-1}}$. Averaging yields \eqref{eq:slope}. The coupling $B_j\geq B_{j-1}$ gives
\begin{equation}
 0\leq d_1\leq\cdots\leq d_N\leq \E[U]s^{k-1}=s^k .
 \label{eq:bounds}
\end{equation}

Set $d_0=0$. Taking differences in \eqref{eq:gate} gives, for $1\leq j\leq N$,
\begin{align}
 \Delta V_k(j)
 &=d_j-[d_j-c]_+ +[d_{j-1}-c]_+ \nonumber\\
 &=\min\{d_j,\max\{c,d_{j-1}\}\}.
 \label{eq:insert}
\end{align}
Entry $j$ is the $j$th smallest element of the ordered list $d_1,\ldots,d_N$ after inserting $c$. Only the first $N$ entries are used. This proves the induction claim and shows that the strict work set is a suffix of the backlog states. The argument includes the cases where $c$ coincides with one or more slopes.

\subsection{Calendar monotonicity and spare capacity}

At $k=1$, the vector $\Delta V_1$ is bounded coordinatewise by $\Delta V_0$. The expectation in \eqref{eq:slope} preserves coordinatewise order. The minimum and maximum in \eqref{eq:insert} do the same. Induction therefore gives $\Delta V_k(j)\leq\Delta V_{k-1}(j)$ and $D_{k+1}(j)\leq D_k(j)$ for each feasible $j$. Thus the alarm threshold can only fall as the deadline approaches.

To see when spare capacity rules out immediate work, prove $\Delta V_k(j)\leq c$ for $1\leq j\leq\min(k,N)$. At $k=1$ the first slope is $\min(s,c)$. Assume the assertion at $k-1$. If $j<k$, the random index in \eqref{eq:slope} is at most $j$, so $D_k(j)\leq sc\leq c$. Inserting $c$ adds one more slope at or below $c$ up to the capacity of the list. This proves the inductive step. Combining this bound with \eqref{eq:bounds} proves Proposition~\ref{prop:threshold}.

\subsection{The size of the clock}

For $0<s<1$, a slot can trigger work only when $k<\log(c)/\log(s)$. The number of slots satisfying $s^k>c$ gives the upper bound
\begin{equation}
 L=\min\{T,\lceil\log(c)/\log(s)\rceil-1\}.
\end{equation}
The strict inequality handles exact powers of $s$. At the benchmark parameters $0.85^8=0.27249$ and $0.85^9=0.23162$, giving $L=8$. For independent releases even a queue of twelve fails to trigger the first of those eight alarms. For global releases that slot is used whenever all twelve issues remain.

\subsection{Where a fixed alarm loses}\label{app:attribution}

For an action $a$ at state $(k,n)$, the cost of taking it once and acting optimally thereafter is $ca+F_k(n-a)$. Its excess over $V_k(n)$ equals $|D_k(n)-c|$ for a disagreement with the optimal action and zero otherwise. Denote the optimal action by $a_k^\star(n)$. Taking expectations under the fixed alarm $\pi_b$ and summing cancels the intermediate values, leaving
\begin{equation}
 J_{\pi_b}-V_T(N)=\sum_{k=1}^T
 \E_{\pi_b}\!\left[|D_k(N_k)-c|\,
 \ind\{A_k\ne a_k^\star(N_k)\}\right].
 \label{eq:excess}
\end{equation}
For independent fixes and $b=4$, the terms from unnecessary work sum to $0.07666$ and those from missed work sum to $0.01112$. At $k=4$ the fixed alarm dispatches a patch below threshold with probability $0.55644$. That slot alone contributes $0.03738$. With mixed releases and $b=6$, the corresponding totals are $0.04476$ and $0.00798$. Both totals vanish under global releases.

\newpage
\section{Dependence and common shocks}\label{app:order}

\subsection{Proof of Theorem~\ref{thm:order}}

For any discretely convex sequence $v(0),\ldots,v(N)$ define its binomial average
\begin{equation}
 G_m(u)=\sum_{j=0}^m \binom{m}{j}u^j(1-u)^{m-j}v(j).
\end{equation}
For $m=0,1$ this is affine. For $m\geq2$, differentiating twice and shifting the indices gives
\begin{equation}
 G_m''(u)=m(m-1)\sum_{j=0}^{m-2}\binom{m-2}{j}u^j(1-u)^{m-2-j}
 \big[v(j+2)-2v(j+1)+v(j)\big]\geq0 .
\end{equation}
Convexity extends to the endpoints by continuity. Let $K_U$ and $K_{\widetilde U}$ be the two release operators. The assumed order implies $(K_Uv)(m)\leq(K_{\widetilde U}v)(m)$ for each $m$.

Both systems have identical terminal losses. If $V^U_{k-1}\leq V^{\widetilde U}_{k-1}$, positivity of the transition matrix and discrete convexity from Appendix~\ref{app:proof} imply
\begin{equation}
 K_U V^U_{k-1}\ \leq\ K_U V^{\widetilde U}_{k-1}\
 \leq\ K_{\widetilde U} V^{\widetilde U}_{k-1}.
\end{equation}
Adding the same action costs and minimizing over the same two feasible actions preserves the inequality. This completes the induction. In the mixture family,
\begin{equation}
 \E\phi(U)=(1-\rho)\phi(s)+\rho[(1-s)\phi(0)+s\phi(1)].
\end{equation}
Convexity makes the coefficient of $\rho$ nonnegative. More generally, Jensen's inequality and the chord between the endpoints show that constant survival probability and global releases give the smallest and largest possible optimal losses among all mixing laws with mean $s$.

\subsection{A fixed alarm for global releases}\label{app:global}

For $\rho=1$ a nontrivial decision is reached only on the path without a complete reset. Along that path a deterministic policy selects a set $B\subseteq\{1,\ldots,T\}$ of at most $N$ patch slots. The probability of reaching a selected slot $k$ with work to do is $s^{T-k}$. At the deadline the project has $N-|B|$ issues open if all releases fail and zero otherwise. Therefore
\begin{equation}
 J(B)=(N-|B|)s^T+c\sum_{k\in B}s^{T-k}.
\end{equation}
For $0<s<1$, adding a slot changes loss by $s^{T-k}(c-s^k)$. Negative changes are most favorable at the smallest $k$. Taking the last $b$ slots as defined in \eqref{eq:global} minimizes the expression. For $s=0$ sleep always wins. For $s=1$ any $\min(N,T)$ distinct work slots attain the minimum. We take $0^0=1$ when a path has yet to encounter a release.

\subsection{Moving the deadline}

With deterministic slot-specific mean survival $s_i$ and independent releases, the same recursion gives
\begin{equation}
 J_\pi=N\prod_{i=1}^{T}s_i+
 \sum_{k=1}^{T}\left(c-\prod_{i=1}^{k}s_i\right)\E_\pi A_k.
\end{equation}
For a release delivered after scoring, put $s_1=1$. The last patch then saves one full unit of terminal loss whenever it can be dispatched. The late-release experiment uses this expression to cross-check all losses and recompute redundancy.

\newpage
\section{Numerical checks and reproducibility}\label{app:simulation}

\subsection{Exact evaluation and paired simulation}

For each policy let $p_k(n)=\Prb_\pi(N_k=n)$. Begin with $p_T(N)=1$. At each slot accumulate $w_k=\sum_n p_k(n)A_k(n)$ and update the distribution by
\begin{equation}
 p_{k-1}(j)=\sum_{n=0}^N p_k(n)K_{n-A_k(n),j}.
\end{equation}
Then $H=\sum_k w_k$, $M=\sum_j j p_0(j)$, and $P_0=p_0(0)$. We check that $cH+M$ agrees with \eqref{eq:identity} and that the optimal policy's forward loss agrees with the backward value.

For each release law the simulation initializes NumPy's PCG64 generator with seed 20170612. For every project and slot it draws a common-release indicator, a common survival indicator, and $N$ independent uniforms. After each policy acts, a policy with $m$ remaining issues counts how many of the first $m$ uniforms fall below that slot's $U$. This couples policies by rank and gives each the transition law in \eqref{eq:transition}. Projects within an environment are independent.

\begin{pagetable}{Paired loss differences for the best fixed alarm minus \Sleeper{}. Intervals use the sample standard deviation of project-level differences divided by $\sqrt{200{,}000}$ and a multiplier of 1.96.}{tab:mc}
\renewcommand{\arraystretch}{1.13}
\begin{tabular*}{.99\linewidth}{@{\extracolsep{\fill}}lrrrr@{}}
\toprule
Release & Exact gain & Simulated gain & Standard error & 95\% interval\\
\midrule
Independent & 0.08777 & 0.08825 & 0.00048 & $[0.08730,0.08920]$\\
Mixed       & 0.05274 & 0.05271 & 0.00059 & $[0.05155,0.05387]$\\
Global      & 0.00000 & 0.00000 & 0.00000 & $[0.00000,0.00000]$\\
\bottomrule
\end{tabular*}
\end{pagetable}

\pagefig{\includegraphics[width=\linewidth]{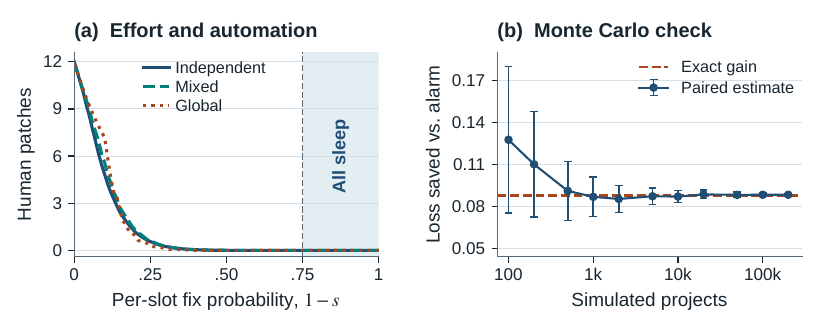}}{Left, exact human effort as the per-slot fix probability varies in increments of 0.01. Shading marks the all-sleep region for $c=0.25$. Right, the independent-release gain estimated from nested prefixes of the same simulation. Bars show pointwise 95\% Monte Carlo intervals.}{fig:check}

\subsection{Parameter grid}

The grid takes $N\in\{4,8,12,16,24\}$, $T\in\{4,8,12,16\}$, $s\in\{0.1,0.2,\ldots,0.9,0.95,1\}$, $c\in\{0.10,0.25,0.40,0.55,0.70\}$, and $\rho\in\{0,0.25,0.50,0.75,1\}$. The implementation sleeps when $D_k(n)-c\leq10^{-12}$ to absorb rounding at ties. It checks convexity, monotone thresholds, the ordering across release laws, and the global formula. In 615 of the 1,100 endpoint comparisons, global releases strictly increase loss. Every other comparison ties within $10^{-9}$.

The source archive includes the transition solver, simulation, exact output tables, and vector figures. Running \texttt{python experiments/run.py} followed by \texttt{python experiments/figures.py} from the project root regenerates the numerical exhibits.
\end{document}